\documentclass[10pt,twocolumn,letterpaper]{article}
\PassOptionsToPackage{table}{xcolor}
\usepackage[pagenumbers]{cvpr}
\usepackage{algorithm}
\usepackage{algpseudocode}
\usepackage{multirow}

\newcommand{\graycell}[1]{\cellcolor{gray!20}#1}

\algrenewcommand\algorithmicrequire{\textbf{Input:}}
\algrenewcommand\algorithmicensure{\textbf{Output:}}

\definecolor{cvprblue}{rgb}{0.21,0.49,0.74}
\usepackage[pagebackref,breaklinks,colorlinks,allcolors=cvprblue]{hyperref}
\usepackage[capitalize]{cleveref}

\title{Aligning Box Coordinates with Geometry for Generative Oriented Object Detection}

\author{
    Chengfeng~Liu$^{1}$ \quad
    Haoran~Zhu$^{1}$ \quad
    Fang~Xu$^{1}$ \quad
    Wen~Yang$^{1}$ \quad
    Guisong~Xia$^{1}$\\
    $^{1}$Wuhan University\\
    {\tt\small liuchengf@whu.edu.cn}
}

\begin{document}
\maketitle

\begin{abstract}

Recent studies have explored new generative formulations of object detection based on diffusion or Flow Matching (FM), offering notable flexibility during inference.
However, when extended to oriented object detection, diffusion- and FM-based detectors exhibit limited performance.
We identify two issues arising from the extension.
(1) During inference, iterative refinement can reduce coordinate distance yet worsen geometric alignment;
(2) During training, coordinate-based losses can produce gradients that conflict with those of IoU-based or Gaussian-based losses.
Both issues reflect an inconsistency between box coordinates and geometry, which we term coordinate–geometry inconsistency.
In this paper, we introduce the Matrix-Log (MaLo) representation, which encodes the covariance matrices of oriented bounding boxes in log-Euclidean space to mitigate this inconsistency.
By incorporating MaLo into an FM-based oriented detector, we propose MaLoFlowDet, with a Gaussian-mixture proposal prior for improved initialization.
Experiments on four datasets show that MaLoFlowDet achieves competitive performance against established detectors and outperforms the evaluated diffusion- and FM-based baselines.
MaLo also enables the adaptation of existing detectors for oriented object detection, demonstrating its transferability.

\end{abstract}

\section{Introduction}

\begin{figure}[!t]
  \centering
  \includegraphics[width=1.\linewidth]{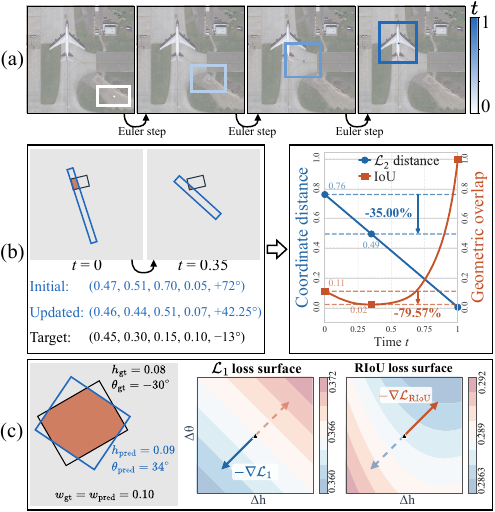}
  {
  \phantomsubcaption\label{fig:fig-1-a}%
  \phantomsubcaption\label{fig:fig-1-b}%
  \phantomsubcaption\label{fig:fig-1-c}%
  }
  \vspace{-3mm}
  \caption{Coordinate–geometry inconsistency in diffusion- and FM-based detectors.
  (a) Generative formulations refine randomly initialized boxes using DDIM or Euler steps.
  (b) An example of misalignment in iterative refinement.
  Updates reduce coordinate distance but may worsen geometric alignment.
  (c) An example of conflicting gradients between regression losses.
  L1 loss $\mathcal{L}_{1}$ and Rotated-IoU loss produce opposing gradients (\ie, $\nabla\mathcal{L}_{1}$ and $\nabla\mathcal{L}_{\mathrm{RIoU}}$) with respect to box parameters.}
  \label{fig:fig-1}
  \vspace{-1.5em}
\end{figure}

Recent studies~\cite{chen2023diffusiondet,baty2025flowdet,nawar2026diffudetr} have explored new generative formulations of object detection based on diffusion or Flow Matching (FM).
During inference, diffusion- and FM-based detectors iteratively refine randomly initialized boxes.
The numbers of boxes and inference steps can be adjusted to meet different inference requirements.
However, we observe significant performance limitations when directly extending these detectors to oriented object detection.

One reason for the performance limitations lies in the representation of Oriented Bounding Boxes (OBBs).
The conventional OBB representation, $(c_x,c_y,w,h,\theta)$, involves an angular coordinate and definition.
For example, a widely used representation defines $\theta$ as the orientation of the longer side and normalizes it to $[-90^\circ,90^\circ)$~\cite{yang2022detecting}.
In diffusion- and FM-based detectors, the conventional representation raises two issues.
(1) \emph{Misalignment in iterative refinement.}
During inference, these detectors use DDIM or Euler steps to refine the coordinates of initial boxes toward those of predicted targets.
However, the distance between boxes in coordinate space does not always faithfully reflect their geometric overlap.
As illustrated in \cref{fig:fig-1-b}, although the coordinate distance to the target decreases by 35.00\%, the Intersection over Union (IoU) decreases by 79.57\% rather than increasing, resulting in misalignment after refinement.
(2) \emph{Conflicting gradients between regression losses.}
DiffusionDet~\cite{chen2023diffusiondet}, for example, combines coordinate-based (\eg, $\mathcal{L}_{1}$) and IoU-based (\eg, GIoU~\cite{rezatofighi2019generalized}) regression losses in set-based training.
When these detectors are extended to oriented object detection, IoU-based losses such as Rotated-IoU loss~\cite{zhou2019iou} may produce gradients that oppose those of coordinate-based losses.
As shown in \cref{fig:fig-1-c}, a local descent step for the $\mathcal{L}_{1}$ loss may increase Rotated-IoU loss, resulting in conflicting gradients.
Our further analyses show that the gradient conflicts can also arise between coordinate-based losses and Gaussian-based losses, such as the KLD loss~\cite{yang2021learning}.
Together, these observations suggest an inconsistency between box coordinates and geometry in the conventional OBB representation.
The inconsistency manifests as geometric misalignment during inference and conflicting gradients during training.
We term this inconsistency \textbf{coordinate--geometry inconsistency}.

To mitigate this inconsistency, we introduce Matrix-Log (MaLo), a new OBB representation.
Since OBB covariances jointly capture box shape and orientation, MaLo directly encodes covariances using the matrix logarithm.
Building on MaLo, we propose MaLoFlowDet, an FM-based oriented detector that refines boxes in MaLo space and employs a Gaussian-Mixture Proposal Prior (GMPP) module for improved proposal initialization.
Finally, experiments on four datasets demonstrate that MaLoFlowDet achieves competitive performance and outperforms existing diffusion- and FM-based detectors.
Further experiments show that existing detectors achieve higher accuracy with MaLo than with the conventional OBB representation, demonstrating the effectiveness and transferability of MaLo.
The main contributions of this paper are as follows.
\begin{itemize}
    \item We identify an inconsistency between box coordinates and geometry in the conventional OBB representation.
    This inconsistency adversely affects detection performance when diffusion- and FM-based approaches are extended to oriented object detection.
    \item We introduce MaLo, a novel OBB representation that directly encodes OBB covariance matrices via the matrix logarithm.
    Our comprehensive analyses demonstrate that MaLo can mitigate coordinate--geometry inconsistency.
    \item We develop MaLoFlowDet, an FM-based oriented detector with better initialization.
    Extensive experiments demonstrate its competitive performance against previous well-established approaches.
    We also verify the transferability of MaLo across existing approaches.
\end{itemize}

\section{Related Work}
\label{Related Work}

\subsection{Diffusion- and FM-based Object Detection}

Diffusion- and FM-based detectors formulate object detection as generative tasks that iteratively refine noisy boxes or object queries.
DiffusionDet~\cite{chen2023diffusiondet} pioneered this paradigm by modeling detection as a denoising diffusion process.
Starting with randomly sampled boxes, DiffusionDet iteratively denoises their coordinates.
Subsequent works, including DiffuDETR and DiffuDINO~\cite{nawar2026diffudetr}, incorporate diffusion into DETR-style architectures~\cite{detr} to generate and refine object queries.
Beyond diffusion, FlowDet~\cite{baty2025flowdet} introduces FM into object detection for efficient iterative refinement.
For oriented object detection, ReDiffDet~\cite{zhao2025rediffdet} formulates detection as a rotation-equivariant denoising process.
Specifically, ReDiffDet represents OBBs as 2D Gaussian distributions and performs denoising on points sampled from these distributions.
The point-based formulation requires additional sampling and distribution reconstruction operations.
In contrast, MaLoFlowDet directly refines boxes in the MaLo parameter space, avoiding point-based denoising.

\subsection{Angular Discontinuity Problem}

The angular discontinuity problem arises from the conventional OBB representation, where geometrically similar boxes can have substantially different parameter values.
Previous studies have mainly addressed this problem along two lines of research.
One line of work mitigates the discontinuity in coordinate space by reformulating angle prediction.
For example, CSL~\cite{yang2020arbitrary}, DCL~\cite{yang2021dense}, and MGAR~\cite{wang2022multigrained} employ angle classification or structured angle representations.
Another line of work incorporates IoU-based measures or Gaussian representations, which account for geometric relationships between boxes during loss design.
IoU-based losses, such as Rotated-IoU~\cite{zhou2019iou}, PIoU~\cite{chen2020piou}, and convex-IoU~\cite{guo2021beyond}, evaluate localization based on spatial overlap.
Gaussian-based losses, including GWD~\cite{yang2021rethinking}, KLD~\cite{yang2021learning}, BD~\cite{yang2022detecting}, and ProbIoU~\cite{murrugarra2024probabilistic}, compare boxes using distance or similarity measures between Gaussian representations.
Extending Gaussian modeling beyond loss design, GauCho~\cite{marques2025gaucho} directly parameterizes Gaussian boxes through Cholesky decomposition.
These approaches motivate further investigation into the relationship between box coordinates and OBB geometry, particularly in diffusion- and FM-based detectors.

\section{MaLo Representation}
\label{sec:MaLo Representation}

In this section, we first describe how to obtain MaLo from OBBs.
We then analyze typical OBB representations in terms of coordinate--geometry consistency.

\subsection{Matrix-Log Parameterization}
\label{matrix-log_coder}

We obtain MaLo by encoding OBB covariance matrices in log-Euclidean space.
Specifically, an OBB with center $(c_x,c_y)$, width $w$, height $h$, and orientation angle $\theta$ can be modeled as a 2D Gaussian distribution $\mathcal{N}(\boldsymbol{\mu},\boldsymbol{\Sigma})$:
\begingroup
\setlength{\abovedisplayskip}{3pt}
\setlength{\belowdisplayskip}{3pt}
\setlength{\abovedisplayshortskip}{2pt}
\setlength{\belowdisplayshortskip}{2pt}
\begin{equation}
\begin{aligned}
&\boldsymbol{\mu} = (c_x, c_y)^\top, \qquad
\boldsymbol{\Sigma} =
\mathbf{R} \mathbf{D} \mathbf{R}^\top,
\\
&\mathbf{R} =
\begin{pmatrix}
\cos\theta & -\sin\theta \\
\sin\theta & \cos\theta
\end{pmatrix}, \space
\mathbf{D} =
\begin{pmatrix}
\kappa w^2 & 0 \\
0 & \kappa h^2
\end{pmatrix},
\label{eq:rot_eig}
\end{aligned}
\end{equation}
\endgroup
where $\mathbf{R}$ is the 2D rotation matrix and
$\kappa$ is the covariance scaling factor.
Following previous works~\cite{yang2021learning,yang2022detecting}, we set $\kappa = 1/4$ in our approach.
For a symmetric positive definite matrix $\boldsymbol{\Sigma}$, the principal matrix logarithm is well defined and symmetric.
We apply a normalized matrix logarithm and parameterize the resulting symmetric matrix through a trace--deviatoric decomposition:
\begin{equation}
\mathbf{H}
=\frac{\frac12\log(4\boldsymbol{\Sigma})-\ln \beta\,\mathbf{I}_2}{\tau}
=m\mathbf{I}_2+
\begin{bmatrix}
p&q\\
q&-p
\end{bmatrix},
\label{eq:matrix-log-coder}
\end{equation}
where $\mathbf{I}_2$ is the $2\times2$ identity matrix, and $\beta$ and $\tau$ are encoding parameters.
We refer to the resulting representation $\mathbf{M}=(c_x,c_y,m,p,q)\in\mathbb{R}^5$ as the Matrix-Log (MaLo) representation.

MaLo parameters have clear geometric interpretations.
The coordinates $(c_x,c_y)$ specify the box center, $m$ determines the box area, and $(p,q)$ jointly encode box anisotropy and orientation without altering the area.
Unlike the conventional OBB representation, MaLo does not require an explicit angle parameter.

\begin{figure}[!t]
  \centering
  \begin{subfigure}{1.\linewidth}
    \centering
    \includegraphics[width=\linewidth]{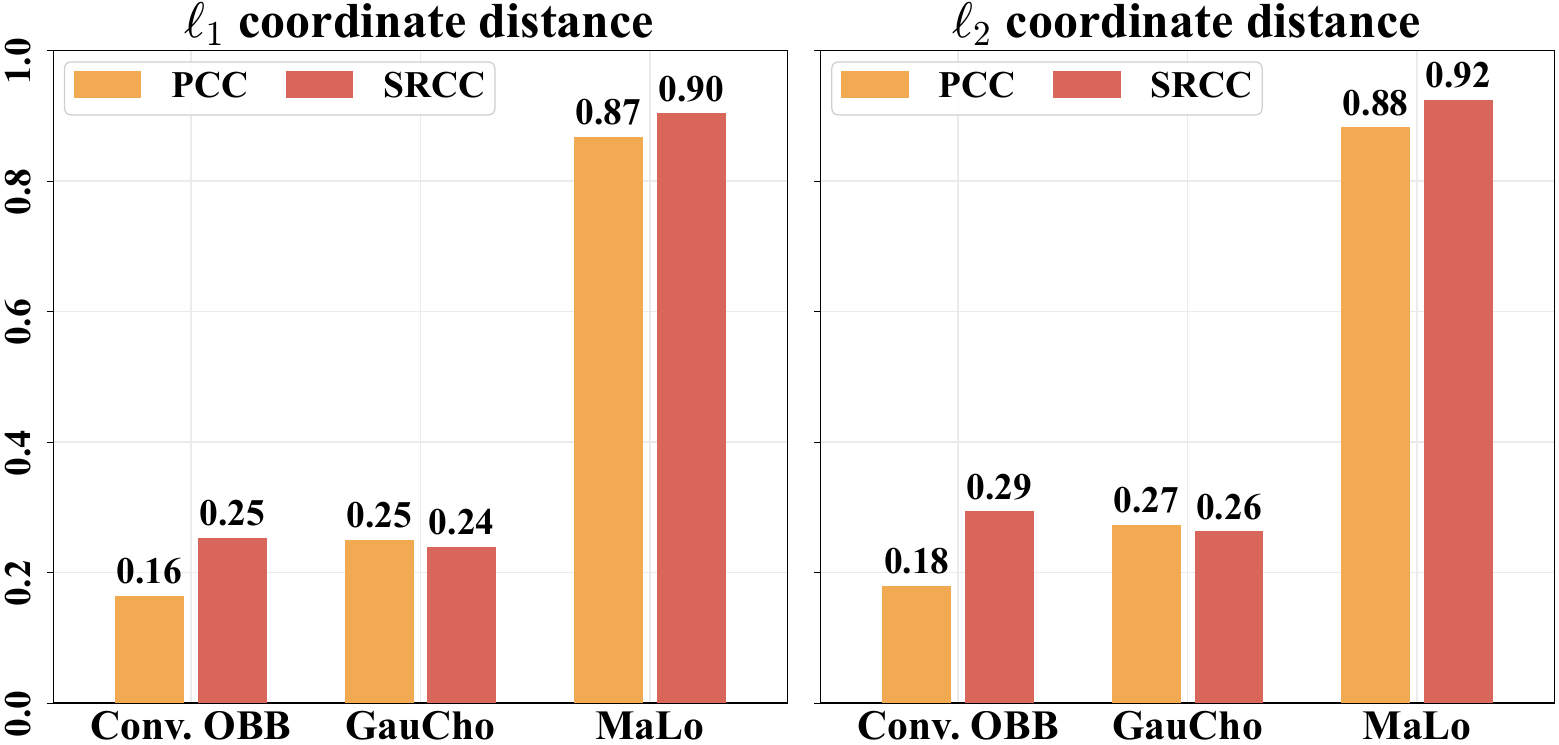}
    \caption{Correlation between coordinate distances and geometric overlap discrepancies.}
    \label{fig:analysis1}
  \end{subfigure}
  \\[0.5em]
  \begin{subfigure}{1.\linewidth}
    \centering
    \includegraphics[width=1.\linewidth]{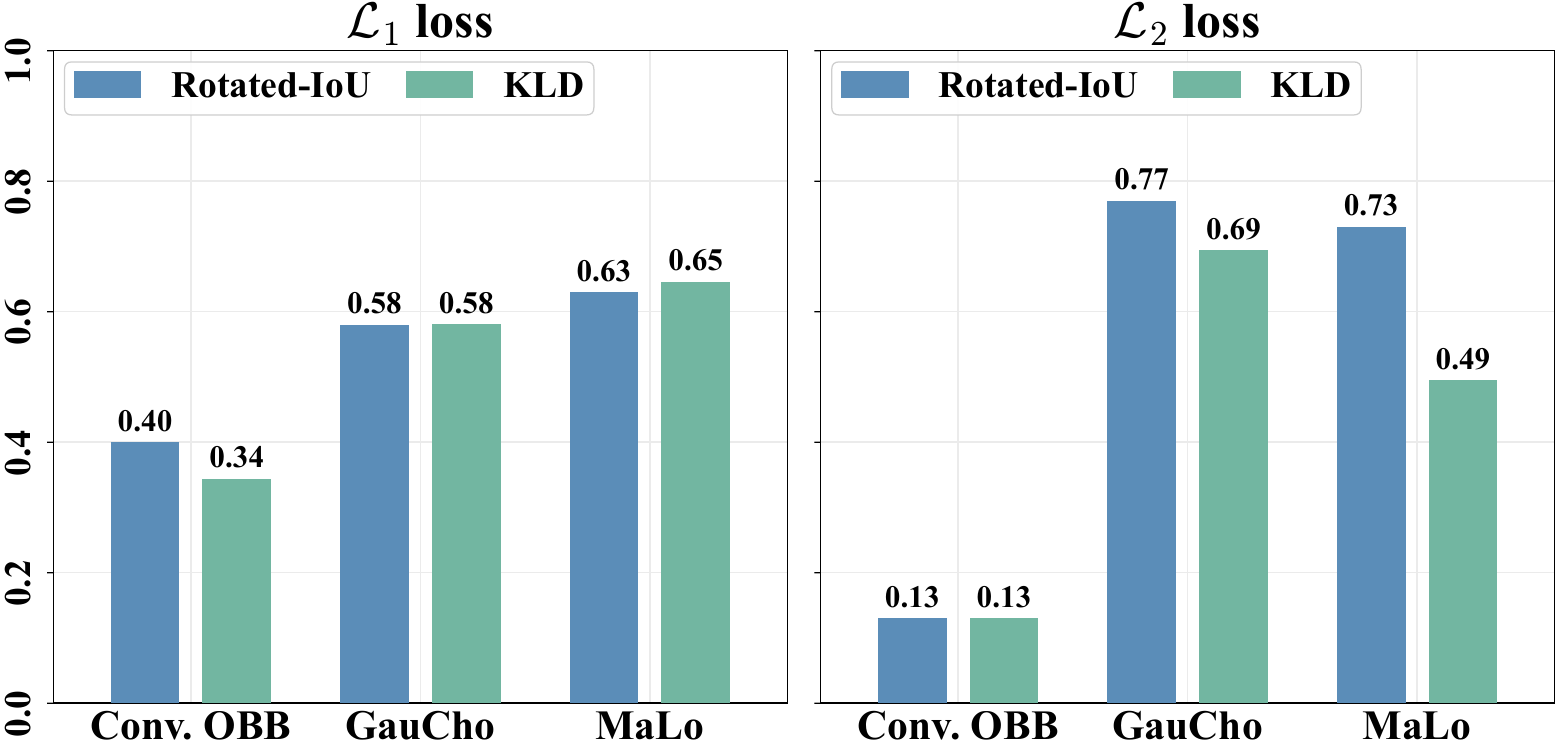}
    \caption{Gradient alignment between regression losses.}
    \vspace{-0.5em}
    \label{fig:analysis2}
  \end{subfigure}
  \caption{Analysis results of OBB representations.}%
  \label{fig:Analysis}
  \vspace{-1.5em}
\end{figure}

\begin{figure*}[!t]
  \centering
  \includegraphics[width=1.\linewidth]{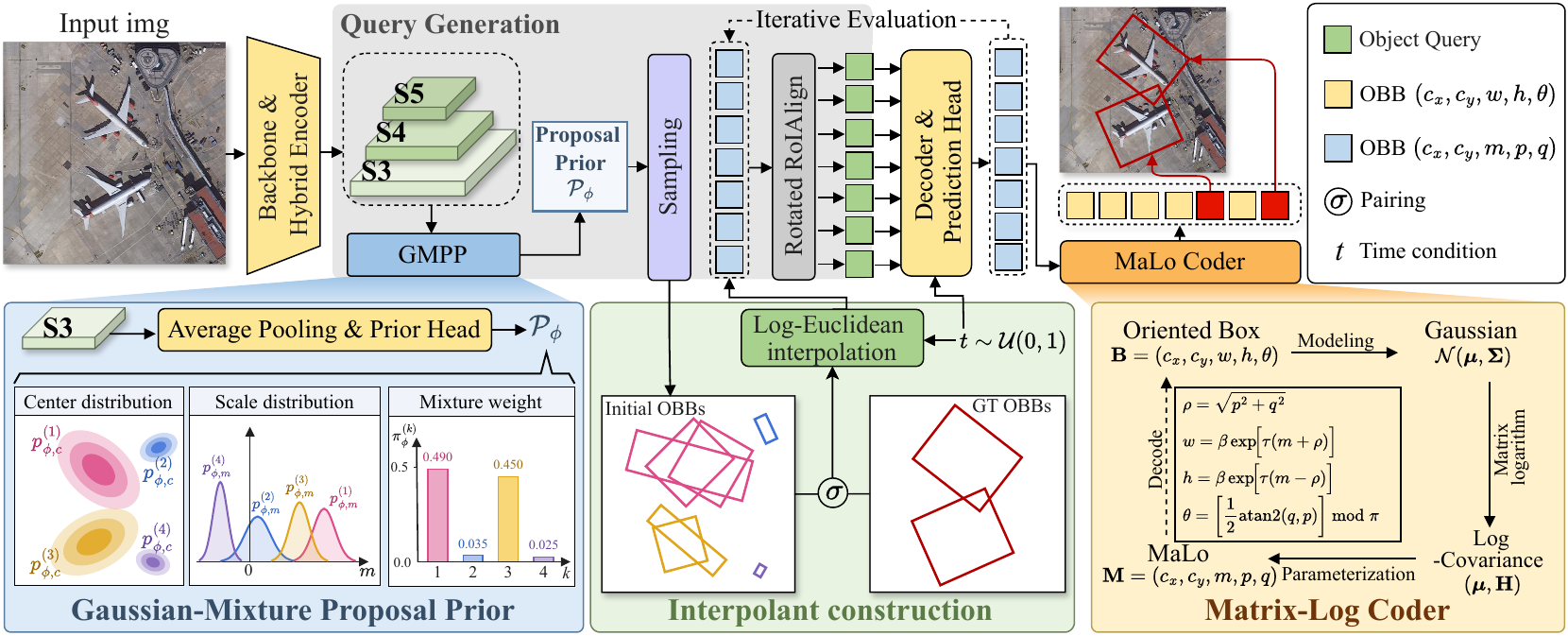}
  \caption{
    Overview of MaLoFlowDet.
    GMPP provides an image-conditioned distribution for sampling initial OBBs.
    The Matrix-Log Coder converts OBB coordinates between the conventional and MaLo representations.
    MaLoFlowDet adopts log-Euclidean interpolation to construct proposal boxes for decoder training.
    The numbers of GMPP components and proposals are set to four and seven, respectively, for illustrative purposes.}
  \label{fig:network}
  \vspace{-1.5em}
\end{figure*}

\subsection{Analysis}

We examine coordinate--geometry consistency across three typical representations, \ie, conventional OBB~\cite{yang2022detecting}, GauCho~\cite{marques2025gaucho}, and MaLo representations.
As aforementioned, the inconsistency manifests in two ways:
(1) Misalignment with reduced coordinate-space distance but degraded geometric overlap;
(2) Conflicting gradients between coordinate-based and other regression losses.
We thus analyze distance correlation and gradient alignment using box pairs generated from DIOR-R~\cite{cheng2022anchor}.

Following DN-DETR~\cite{li2022dndetr}, we generate box pairs by adding noise to the centers and sizes of Ground-Truth (GT) boxes, with a noise magnitude controlled by $\lambda$.
Specifically, given a normalized GT box $B=(c_x,c_y,w,h,\theta)$,
we sample the proposal coordinates $\tilde c_x$, $\tilde c_y$,
$\tilde w$, and $\tilde h$ from
$\mathcal{U}[c_x-\tfrac{\lambda w}{2},c_x+\tfrac{\lambda w}{2}]$,
$\mathcal{U}[c_y-\tfrac{\lambda h}{2},c_y+\tfrac{\lambda h}{2}]$,
$\mathcal{U}[(1-\lambda)w,(1+\lambda)w]$, and
$\mathcal{U}[(1-\lambda)h,(1+\lambda)h]$, respectively.
The proposal angle $\tilde\theta$ is sampled uniformly from the full valid angular range.
We set $\lambda=0.4$ and generate $10^5$ proposal--GT box pairs for subsequent analyses.
Additional results under other settings are provided in the supplementary material.

\textbf{Distance--overlap correlation.}
We evaluate the relationship between coordinate distance and geometric overlap.
We adopt $\ell_1$ and $\ell_2$ norms to measure coordinate distances and $1-\mathrm{IoU}$ to measure geometric overlap discrepancies.
Then, the Pearson Correlation Coefficient (PCC) and Spearman’s Rank Correlation Coefficient (SRCC) values are calculated between the coordinate distances and overlap discrepancies for all box pairs.
As shown in \cref{fig:analysis1}, MaLo achieves PCC/SRCC values of 0.87/0.90 for $\ell_1$ distance and 0.88/0.92 for $\ell_2$ distance, exceeding those of conventional OBB and GauCho representations.
These strong positive correlations suggest that smaller coordinate distances under the MaLo representation tend to correspond to better geometric alignment.

\textbf{Gradient alignment.}
We evaluate the gradient alignment of coordinate-based losses with both IoU-based and Gaussian-based losses.
We adopt $\mathcal{L}_1$ and $\mathcal{L}_2$ as coordinate-based losses, Rotated-IoU loss~\cite{zhou2019iou} as an IoU-based loss, and KLD loss~\cite{yang2021learning} as a Gaussian-based loss.
For each box pair and loss combination, we compute the gradients of the two losses with respect to the five coordinates $\mathbf{p}$ of each representation.
Gradient alignment is measured using cosine similarity:
\begin{equation}
C =
\frac{
(\nabla_{\mathbf{p}} L_{\mathrm{crd}})^\top
\nabla_{\mathbf{p}} L_{\mathrm{geo}}
}{
\|\nabla_{\mathbf{p}} L_{\mathrm{crd}}\|_2
\|\nabla_{\mathbf{p}} L_{\mathrm{geo}}\|_2
},
\label{eq:gradient-alignment}
\end{equation}
where $L_{\mathrm{crd}}$ denotes a coordinate-based loss and $L_{\mathrm{geo}}$ denotes either the Rotated-IoU loss or KLD loss.
Higher mean cosine similarity indicates stronger gradient alignment.
As shown in \cref{fig:analysis2}, MaLo achieves higher mean cosine similarity than the conventional OBB representation across all loss combinations.
For example, with the $\mathcal{L}_{1}$ and KLD losses, the mean cosine similarity increases from $0.34$ to $0.65$.
These results show that MaLo improves gradient compatibility relative to the conventional OBB representation.

\section{MaLoFlowDet}
\label{MaLoFlowDet}

Building on MaLo, we develop MaLoFlowDet, an FM-based generative approach for oriented object detection.
As shown in \cref{fig:network}, MaLoFlowDet adopts an RT-DETR-style architecture~\cite{rtdetr} with an $L$-layer decoder.
Unlike RT-DETR, which selects encoder features for query initialization, MaLoFlowDet samples random boxes from an image-conditioned Gaussian-Mixture Proposal Prior (GMPP) and extracts the corresponding query features using rotated RoIAlign~\cite{xie2021orientedrcnn}.
FiLM~\cite{perez2018film} injects the time condition $t$ into the decoder, while the Matrix-Log Coder converts OBBs between the conventional and MaLo representations.

\subsection{Gaussian-Mixture Proposal Prior (GMPP)}

MaLoFlowDet starts with randomly sampled boxes.
GMPP is therefore designed to improve the quality of initial boxes.
Specifically, leveraging MaLo, GMPP models initial box centers $(c_x,c_y)$ and the scale-related parameter $m$ using an image-conditioned Gaussian Mixture Model (GMM):
\begingroup
\setlength{\abovedisplayskip}{3pt}
\setlength{\belowdisplayskip}{3pt}
\setlength{\abovedisplayshortskip}{2pt}
\setlength{\belowdisplayshortskip}{2pt}
\begin{equation}
\begin{aligned}
&\mathcal{P}_{\phi}(c_x,c_y,m)
=\sum_{k=1}^{K}
\pi_{\phi}^{(k)}\,
p_{\phi}^{(k)}(c_x,c_y,m)
\\[-2pt]
&=\sum_{k=1}^{K}
\pi_{\phi}^{(k)}\,
p_{\phi,c}^{(k)}(c_x,c_y)\,
p_{\phi,m}^{(k)}(m).
\end{aligned}
\label{eq:prior-gmm}
\end{equation}
\endgroup
$K$ is the number of GMM components and $\pi_{\phi}^{(k)}$ is the mixture weight of the $k$-th component.
Each component distribution $p_{\phi}^{(k)}$ consists of a bivariate Gaussian center distribution $p_{\phi,c}^{(k)}$ and a univariate Gaussian scale distribution $p_{\phi,m}^{(k)}$.

As illustrated in \cref{fig:network}, we apply adaptive average pooling to shallow image features to obtain $K$ queries.
For each query, a prior head predicts the center and scale distribution parameters and a positive intensity $a_{\phi}^{(k)}$ for the corresponding GMM component.
Summing the component intensities yields the total intensity $\Lambda$, which represents the expected number of objects in the input image.
Normalizing these intensities by $\Lambda$ gives the mixture weights.

\begin{algorithm}[t]
\caption{Training Procedure of MaLoFlowDet}
\label{alg:train}
\begin{algorithmic}[1]
\Require Image $\mathbf{I}$, GT boxes $\mathcal{B}_{\mathrm{gt}}$,
GT labels $\mathcal{Y}_{\mathrm{gt}}$
\Ensure Training loss $\mathcal{L}$

\State $\mathbf{F}\gets\operatorname{ImageEncoder}(\mathbf{I})$
\State $(\mathcal{P}_{\phi},\Lambda)
\gets\operatorname{PriorHead}(\mathbf{F})$
\State $\mathcal{M}_{\mathrm{gt}}
\gets\operatorname{MatrixLogCoder}(\mathcal{B}_{\mathrm{gt}})$
\State $\mathcal{M}_1
\gets\operatorname{GTPadding}
(\mathcal{M}_{\mathrm{gt}},\mathcal{P}_{\phi})$
\State $r_{\mathrm{gt}}^i
\gets\operatorname{ComponentRouter}
(\mathcal{M}_1^i,\mathcal{P}_{\phi}),
\quad \forall i$
\State $\mathcal{M}_0
\gets\{\operatorname{Sample}(r_{\mathrm{gt}}^i,\mathcal{P}_{\phi})\}_i$
\State $\sigma\gets\operatorname{Pairing}
(\mathcal{M}_0,\mathcal{M}_1)$
\State $t\sim\mathcal{U}(0,1)$
\State $\mathcal{M}_t
\gets\{(1-t)\mathbf{M}_0^i
+t\mathbf{M}_1^{\sigma(i)}\}_i$
\State $(\widehat{\mathcal{M}}_{\mathrm{pred}},
\widehat{\mathcal{Y}}_{\mathrm{pred}})
\gets\operatorname{Decoder}(\mathcal{M}_t,\mathbf{F},t)$
\State $\mathcal{L}\gets\operatorname{Loss}
(\widehat{\mathcal{M}}_{\mathrm{pred}},
\widehat{\mathcal{Y}}_{\mathrm{pred}};
\mathcal{M}_{\mathrm{gt}},\mathcal{Y}_{\mathrm{gt}};
\mathcal{P}_{\phi},\Lambda)$
\State \Return $\mathcal{L}$
\end{algorithmic}
\end{algorithm}

\subsection{Training}

We introduce an FM-based training procedure for MaLoFlowDet.
Specifically, MaLoFlowDet constructs interpolated boxes $\mathcal{M}_t$ between initial and target boxes for training.
Given $\mathcal{M}_t$ and time condition $t$, its decoder predicts target boxes and categories.
The training procedure is summarized in Algorithm~\ref{alg:train}.

\textbf{Interpolant construction.}
Given GT boxes $\mathcal{B}_{\mathrm{gt}}$, the Matrix-Log Coder converts them into MaLo representations $\mathcal{M}_{\mathrm{gt}}$.
Following the padding strategy of DiffusionDet~\cite{chen2023diffusiondet}, we pad $\mathcal{M}_\mathrm{gt}$ with additional samples from GMPP.
We denote the padded targets by $\mathcal{M}_1$.
During training, MaLoFlowDet samples initial boxes $\mathcal{M}_{\mathrm{0}}$ from GMPP conditioned on $\mathcal{M}_1$.
Specifically, each target box $\mathbf{M}_1^i=(c_x^i,c_y^i,m^i,p^i,q^i)$ is first assigned to the Gaussian component with the highest likelihood:
\begin{equation}
r_{\mathrm{gt}}^i
=
\underset{k\in\{1,\ldots,K\}}{\arg\max}
\log p_{\phi}^{(k)}(c_x^i,c_y^i,m^i).
\label{eq:stage2-component-assignment}
\end{equation}
For each target box, we then sample $(c_x,c_y,m)$ from its assigned GMPP component and $(p,q)$ independently from $\mathcal{N}(\mathbf{0},\mathbf{I}_2)$, obtaining the corresponding initial box $\mathbf{M}_0^i$.
Let $\sigma$ denote the initial--target pairing strategy, where $\mathbf{M}_0^i$ is paired with $\mathbf{M}_1^{\sigma(i)}$.
We adopt identity pairing in MaLoFlowDet, with $\sigma(i)=i$.
For $t\sim\mathcal{U}(0,1)$, an interpolated box $\mathbf{M}_t^i$ is constructed as
\begin{equation}
\mathbf{M}_t^i
=
(1-t)\mathbf{M}_0^i
+t\mathbf{M}_1^{\sigma(i)}.
\label{eq:stage2-interpolation}
\end{equation}
Linear interpolation of MaLo coordinates corresponds to log-Euclidean interpolation of OBB covariances.
The decoder takes interpolated boxes, image features, and the time condition as inputs to predict targets and categories.

\textbf{Training losses.}
We train MaLoFlowDet using two complementary losses.
First, we employ the Poisson Point Process Negative Log-Likelihood (PPP-NLL)~\cite{riedlinger2026towards} to learn an image-conditioned prior over object locations and scales.
For an image with $G$ GT boxes, the prior loss is defined as
\begin{equation}
\mathcal{L}_{\mathrm{prior}}
=
\Lambda-G\log\Lambda
-\sum_{i=1}^{G}
\log \mathcal{P}_{\phi}(c_x^i,c_y^i,m^i),
\label{eq:prior-loss}
\end{equation}
where $\Lambda$ denotes the expected object count.
Second, following DiffusionDet~\cite{chen2023diffusiondet}, we adopt a set prediction loss for classification and localization.
The total loss is
\begin{equation}
\begin{aligned}
\mathcal{L}_{\mathrm{total}}
&=
\lambda_{\mathrm{cls}} \cdot L_{\mathrm{cls}}
+ \lambda_{\mathrm{loc}} \cdot L_{\mathrm{loc}} \\
&\quad + \lambda_{\mathrm{KLD}} \cdot L_{\mathrm{KLD}}
+ \lambda_{\mathrm{prior}} \cdot \mathcal{L}_{\mathrm{prior}},
\label{eq:total-loss}
\end{aligned}
\end{equation}
where $L_{\mathrm{cls}}$ denotes the focal loss~\cite{lin2017focal}, $L_{\mathrm{loc}} $ denotes the $\mathcal{L}_{1}$ loss, and $L_{\mathrm{KLD}}$ denotes the KLD loss~\cite{yang2021learning} applied to boxes represented by MaLo.

\begin{algorithm}[!t]
\caption{Inference Procedure of MaLoFlowDet}
\label{alg:Inference}
\begin{algorithmic}[1]

\Require Image $\mathbf{I}$, proposal count $N$, step count $S$
\Ensure Predicted boxes $\mathcal{B}_{\mathrm{pred}}$,
        labels $\mathcal{Y}_{\mathrm{pred}}$

\State $\mathbf{F} \gets
       \operatorname{ImageEncoder}(\mathbf{I})$
\State $\mathcal{P}_{\phi} \gets
       \operatorname{PriorHead}(\mathbf{F})$
\State $\mathcal{M} \gets
       \operatorname{MultinomialSample}
       (\mathcal{P}_{\phi},N)$
\State $\{t_s\}_{s=0}^{S} \gets
       \operatorname{Linspace}(0,1,S+1)$

\For{$s=0,\ldots,S-1$}
    \State $(\mathcal{M}_{\mathrm{pred}},
             \mathcal{Y}_{\mathrm{pred}}) \gets
           \operatorname{Decoder}
           (\mathcal{M},\mathbf{F},t_s)$
    \State $\mathcal{V}_{\mathrm{pred}} \gets
           (\mathcal{M}_{\mathrm{pred}}-\mathcal{M})/({1-t_s})$
    \State $\mathcal{M} \gets
           \mathcal{M}
           +(t_{s+1}-t_s)\mathcal{V}_{\mathrm{pred}}$
    \State $\mathcal{M} \gets
           \operatorname{BoxRenewal}(\mathcal{M})$
\EndFor

\State $\mathcal{B}_{\mathrm{pred}} \gets
       \operatorname{MatrixLogCoder}(\mathcal{M})$
\State \Return $\mathcal{B}_{\mathrm{pred}},
                \mathcal{Y}_{\mathrm{pred}}$

\end{algorithmic}
\end{algorithm}

\subsection{Inference}

We introduce an FM-based iterative inference procedure for MaLoFlowDet, as summarized in Algorithm~\ref{alg:Inference}.
Specifically, MaLoFlowDet first selects GMM components via multinomial sampling according to the mixture weights $\{\pi_\phi^{(i)}\}_{i=1}^{K}$ and then samples initial boxes from the selected components.
During iterative refinement, the resulting boxes $\mathcal{M}$ are progressively refined over $S$ Euler steps.
Following DiffusionDet~\cite{chen2023diffusiondet}, box renewal replaces low-confidence boxes with new samples from the prior.
Finally, the Matrix-Log Coder decodes the refined MaLo coordinates into conventional OBBs.

\section{Experiments}
\label{Experiments}

\begin{table*}[!t]
\caption{Detection results on DOTA-v1.0.
Back. and R. stand for Backbone and Rotated, respectively.
Boldface indicates the highest mAP.}
\label{tab:dotaResults}
\centering
\setlength{\tabcolsep}{3pt}
\renewcommand{\arraystretch}{1}
\resizebox{\linewidth}{!}{%
\begin{tabular}{@{}l|c|*{15}{c}|c@{}}
\toprule
Approach & Back. & PL & BD & BR & GTF & SV & LV & SH & TC & BC & ST & SBF & RA & HA & SP & HC & \textbf{mAP} \\
\midrule
\graycell{$\blacktriangledown$~\textit{One-stage}} & \graycell{} & \multicolumn{15}{c|}{\graycell{}} & \graycell{} \\
PSC~\cite{yu2023phase} & R50 & 88.24 & 74.42 & 48.63 & 63.44 & 79.98 & 80.76 & 87.59 & 90.88 & 82.02 & 71.58 & 59.12 & 60.78 & 65.78 & 71.21 & 53.06 & 71.83 \\
R3Det~\cite{r3det} & R101 & 88.76 & 83.09 & 50.91 & 67.27 & 76.23 & 80.39 & 86.72 & 90.78 & 84.68 & 83.24 & 61.98 & 61.35 & 66.91 & 70.63 & 53.94 & 73.79 \\
S2A-Net~\cite{han2021s2anet} & R50 & 89.11 & 82.84 & 48.37 & 71.11 & 78.11 & 78.39 & 87.25 & 90.83 & 84.90 & 85.64 & 60.36 & 62.60 & 65.26 & 69.13 & 57.94 & 74.12 \\
CFA~\cite{guo2021beyond} & R50 & 88.34 & 83.09 & 51.92 & 72.23 & 79.95 & 78.68 & 87.25 & 90.90 & 85.38 & 85.71 & 59.63 & 63.05 & 73.33 & 70.36 & 47.86 & 74.51 \\
SASM~\cite{hou2022shape} & R50 & 86.42 & 78.97 & 52.47 & 69.84 & 77.30 & 75.99 & 86.72 & 90.89 & 82.63 & 85.66 & 60.13 & 68.25 & 73.98 & 72.22 & 62.37 & 74.92 \\
\midrule
\graycell{$\blacktriangledown$~\textit{Two-stage}} & \graycell{} & \multicolumn{15}{c|}{\graycell{}} & \graycell{} \\
RoI Transformer~\cite{roitransformer} & R50 & 88.65 & 82.60 & 52.53 & 70.87 & 77.93 & 76.67 & 86.87 & 90.71 & 83.83 & 82.51 & 53.95 & 67.61 & 74.67 & 68.75 & 61.03 & 74.61 \\
Gliding Vertex~\cite{xu2020gliding} & R101 & 89.64 & 85.00 & 52.26 & 77.34 & 73.01 & 73.14 & 86.82 & 90.74 & 79.02 & 86.81 & 59.55 & 70.91 & 72.94 & 70.86 & 57.32 & 75.02 \\
AOPG~\cite{cheng2022anchor} & R50 & 89.27 & 83.49 & 52.50 & 69.97 & 73.51 & 82.31 & 87.95 & 90.89 & 87.64 & 84.71 & 60.01 & 66.12 & 74.19 & 68.30 & 57.80 & 75.24 \\
DODet~\cite{cheng2022dual} & R50 & 89.34 & 84.31 & 51.39 & 71.04 & 79.04 & 82.86 & 88.15 & 90.90 & 86.88 & 84.91 & 62.69 & 67.63 & 75.47 & 72.22 & 45.54 & 75.49 \\
Oriented R-CNN~\cite{xie2021orientedrcnn} & R50 & 89.46 & 82.12 & 54.78 & 70.86 & 78.93 & 83.00 & 88.20 & 90.90 & 87.50 & 84.68 & 63.97 & 67.69 & 74.94 & 68.84 & 52.28 & 75.87 \\
\midrule
\graycell{$\blacktriangledown$~\textit{End-to-end}} & \graycell{} & \multicolumn{15}{c|}{\graycell{}} & \graycell{} \\
EMO2-DETR~\cite{hu2023emo2} & R50 & 88.08 & 77.91 & 43.17 & 62.91 & 74.01 & 75.09 & 79.21 & 90.88 & 81.50 & 84.04 & 51.92 & 59.44 & 64.74 & 71.81 & 58.96 & 70.91 \\
ARS-DETR~\cite{arsdetr} & R50 & 86.97 & 75.56 & 48.32 & 69.20 & 77.92 & 77.94 & 87.69 & 90.50 & 77.31 & 82.86 & 60.28 & 64.58 & 74.88 & 71.76 & 66.62 & 74.16 \\
OrientedFormer~\cite{orientedformer} & R50 & 88.14 & 79.13 & 51.96 & 67.34 & 81.02 & 83.26 & 88.29 & 90.90 & 85.57 & 86.25 & 60.84 & 66.36 & 73.81 & 71.23 & 56.49 & 75.37 \\
RQFormer~\cite{zhao2025rqformer} & R50 & 87.45 & 78.57 & 47.36 & 69.01 & 79.58 & 81.27 & 88.53 & 90.89 & 82.80 & 86.21 & 58.68 & 64.20 & 75.21 & 74.44 & 61.39 & 75.04 \\
\midrule
\graycell{$\blacktriangledown$~\textit{Diffusion}} & \graycell{} & \multicolumn{15}{c|}{\graycell{}} & \graycell{} \\
R. DiffusionDet~\cite{chen2023diffusiondet} (1@300) & R50 & 86.96 & 73.43 & 52.46 & 75.84 & 62.81 & 75.97 & 76.69 & 90.71 & 86.94 & 73.69 & 64.38 & 64.56 & 69.15 & 70.15 & 63.50 & 72.48 \\
ReDiffDet~\cite{zhao2025rediffdet} (1@300) & ReR50 & 86.32 & 78.72 & 51.56 & 71.89 & 80.05 & 84.73 & 88.75 & 90.84 & 85.92 & 86.69 & 59.48 & 57.74 & 75.19 & 68.43 & 65.37 & 75.45 \\
\midrule
\graycell{$\blacktriangledown$~\textit{Flow matching}} & \graycell{} & \multicolumn{15}{c|}{\graycell{}} & \graycell{} \\
R. FlowDet~\cite{baty2025flowdet} (1@300) & R50 & 86.87 & 70.20 & 52.94 & 77.64 & 61.37 & 75.37 & 72.98 & 90.61 & 85.80 & 73.14 & 64.12 & 58.29 & 69.39 & 69.69 & 64.36 & 71.52 \\
\textbf{R. FlowDet w/ MaLo (1@300)} & R50 & 88.11 & 78.66 & 53.63 & 74.61 & 64.37 & 76.58 & 77.98 & 90.81 & 86.71 & 79.50 & 63.41 & 62.47 & 77.28 & 71.74 & 67.46 & 74.22 \\
\textbf{MaLoFlowDet (1@300)} & R50 & 88.53 & 84.25 & 54.85 & 71.32 & 73.59 & 78.93 & 85.94 & 90.80 & 85.69 & 86.24 & 57.79 & 64.25 & 77.66 & 73.31 & 74.65 & 76.52 \\
\textbf{MaLoFlowDet (3@300)} & R50 & 88.44 & 84.33 & 54.66 & 71.09 & 78.21 & 84.31 & 88.00 & 90.79 & 86.96 & 86.71 & 61.77 & 68.33 & 77.95 & 73.42 & 72.52 & 77.83 \\
\textbf{MaLoFlowDet (3@900)} & R50 & 88.27 & 84.88 & 54.79 & 72.98 & 79.95 & 84.60 & 88.59 & 90.85 & 86.97 & 87.40 & 62.55 & 68.41 & 77.88 & 73.33 & 73.75 & \textbf{78.35} \\
\bottomrule
\end{tabular}%
}
\vspace{-1em}
\end{table*}

\begin{table}[!t]
  \caption{OBB detection results on DOTA-v1.5 and DOTA-v2.0.}
  \label{tab:dotav2Results}
  \centering
  \renewcommand{\arraystretch}{1}
  \setlength{\tabcolsep}{2pt}
  \resizebox{\linewidth}{!}{%
    \begin{tabular}{@{}ccccc@{}}
      \toprule[1.0pt]
      {Approach}
        & R. RetinaNet~\cite{lin2017focal}
        & RoI Trans.~\cite{roitransformer}
        & O. Former~\cite{orientedformer}
        & DCFL~\cite{xu2023dynamic} \\
      {Backbone}
        & R50 & R50 & R50 & R50 \\
      {DOTA-v1.5}
        & 59.16 & 65.50 & 67.06 & 67.37 \\
      {DOTA-v2.0}
        & 46.68 & 52.81 & 54.27 & 51.57 \\
      \midrule[1.0pt]
      {Approach}
        & R. DiffusionDet~\cite{chen2023diffusiondet}
        & ReDiffDet~\cite{zhao2025rediffdet}
        & R. FlowDet~\cite{baty2025flowdet}
        & \textbf{MaLoFlowDet} \\
      {Backbone}
        & R50 & ReR50 & R50 & R50 \\
      {DOTA-v1.5}
        & 65.23 & 68.00 & 64.22 & \textbf{69.43} \\
      {DOTA-v2.0}
        & 53.21 & 55.76 & 53.44 & \textbf{56.00} \\
      \bottomrule[1.0pt]
    \end{tabular}%
  }
  \vspace{-1em}
\end{table}

\subsection{Experimental Setup}

\textbf{Datasets.}
We conduct experiments on four datasets, \ie, DOTA-v1.0~\cite{dota}/1.5/2.0~\cite{ding2021dotav2} and DIOR-R~\cite{cheng2022anchor}.
DOTA-v1.0/1.5/2.0 are large-scale benchmarks for oriented object detection.
DOTA-v1.0 contains 2,806 images with 15 categories.
DOTA-v1.5 shares the same images as DOTA-v1.0, but expands to 16 categories.
DOTA-v2.0 contains 11,268 images across 18 categories.
DIOR-R comprises 23,463 images across 20 categories, each with a resolution of $800\times800$.
For DOTA, we train on the trainval set and evaluate on the test set.
DOTA images are cropped into $1024\times1024$ patches with a 200-pixel overlap for single-scale training.
Random flipping and rotation are applied to DOTA, while only random flipping is applied to DIOR-R.
Test results for the three DOTA datasets are obtained through their respective official evaluation servers.

\textbf{Implementation details.}
We conduct all experiments on NVIDIA RTX 4090 GPUs with a total batch size of 8.
Parameters $K$, the number of training proposals $N_\mathrm{train}$, $L$, $\beta$, and $\tau$ are set to $4096$, $300$, $6$, $0.05$, and $\ln 2$, respectively.
Loss weights $\lambda_{\mathrm{cls}}$, $\lambda_{\mathrm{loc}}$, $\lambda_{\mathrm{KLD}}$, and $\lambda_{\mathrm{prior}}$ are set to $2.0$, $2.5$, $1.0$, and $0.1$, respectively.
We train the model for 72 epochs using AdamW~\cite{adamw} with a base learning rate of $10^{-4}$ and a weight decay of $10^{-4}$.
The backbone learning rate is set to one-tenth of the base rate.
Following DiffusionDet~\cite{chen2023diffusiondet}, we ensemble predictions from all iterative steps using non-maximum suppression to obtain final detections.

\subsection{Main Results}

\textbf{Results on DOTA-v1.0.}
\Cref{tab:dotaResults} compares MaLoFlowDet with modern one-stage, two-stage, end-to-end, diffusion-based, and FM-based detectors.
With 1 iterative step and 300 boxes, MaLoFlowDet (1@300) achieves 76.52\% mAP.
Increasing to 3 steps and 900 boxes further improves mAP to 78.35\%, surpassing all compared approaches.
We also replace the conventional OBB representation with MaLo in Rotated FlowDet~\cite{baty2025flowdet}.
With MaLo, Rotated FlowDet (1@300) improves mAP by 2.70 points.
These results support the effectiveness of MaLo for FM-based detectors.

\begin{table}[!t]
    \caption{Results for selected categories and mAP on DIOR-R.}
    \label{tab:diorResults}
    \centering
    \renewcommand{\arraystretch}{1}
    \resizebox{\linewidth}{!}{%
    \begin{tabular}{l*{5}{c}}
        \toprule
        Approach & Back. & APL & BR & WM & \textbf{mAP} \\
        \midrule
        \rowcolor{gray!15}
        \multicolumn{6}{l}{$\blacktriangledown$~\textit{One-stage, two-stage, and end-to-end}} \\
        DCFL~\cite{xu2023dynamic} & R50 & 68.60 & 42.10 & 70.90 & 66.80 \\
        Gliding Vertex~\cite{xu2020gliding} & R50 & 65.35 & 33.88 & 65.04 & 60.06 \\
        RoI Transformer~\cite{roitransformer} & R50 & 63.34 & 40.68 & 65.52 & 63.87 \\
        AOPG~\cite{cheng2022anchor} & R50 & 62.39 & 40.90 & 69.99 & 64.41 \\
        ARS-DETR~\cite{arsdetr} & R50 & 68.00 & 41.13 & 70.28 & 66.12 \\
        OrientedFormer~\cite{orientedformer} & R50 & 65.65 & 41.90 & 69.56 & 67.28 \\
        RQFormer~\cite{zhao2025rqformer} & R50 & 67.31 & 44.49 & 65.05 & 67.31 \\
        \midrule
        \rowcolor{gray!15}
        \multicolumn{6}{l}{$\blacktriangledown$~\textit{Diffusion and flow matching}} \\
        R. DiffusionDet~\cite{chen2023diffusiondet} (3@300) & R50 & 70.73 & 47.27 & 68.95 & 66.78 \\
        ReDiffDet~\cite{zhao2025rediffdet} (1@300) & ReR50 & 71.36 & 47.12 & 67.23 & 68.05 \\
        R. FlowDet~\cite{baty2025flowdet} (3@300) & R50 & 69.97 & 46.97 & 68.12 & 65.78 \\
        \textbf{R. FlowDet w/ MaLo (3@300)} & R50 & 72.97 & 47.89 & 66.62 & 67.18 \\
        \textbf{MaLoFlowDet (1@300)} & R50 & 78.83 & 51.02 & 70.77 & 70.68 \\
        \textbf{MaLoFlowDet (3@300)} & R50 & 79.84 & 51.73 & 71.35 & 71.44 \\
        \textbf{MaLoFlowDet (3@900)} & R50 & 79.97 & 52.19 & 71.57 & \textbf{72.49} \\
        \bottomrule
    \end{tabular}%
    }
    \vspace{-1em}
\end{table}

\begin{table*}[!t]
\caption{MaLoFlowDet ablation experiments.
Effects of the number of decoder layers $L$, the number of Gaussian components $K$,
encoding parameters $\beta$ and $\tau$,
pairing strategy $\sigma$, and network components.
}
\label{tab:ablation}
\centering
\footnotesize
\setlength{\tabcolsep}{1.5pt}
\renewcommand{\arraystretch}{1.25}
\begin{minipage}[t]{0.17\textwidth}
\vspace{0pt}
\raggedright
\begin{minipage}[t][62bp][t]{\linewidth}
\vspace{0pt}
\centering
\begin{tabular}{@{}cccc@{}}
\hline
L & Params & FLOPs & \textbf{mAP} \\
\hline
4 & 50M & 179G & 69.21 \\
5 & 53M & 183G & 70.14  \\
\rowcolor{gray!15}
6 & 56M & 187G & \textbf{70.68} \\
7 & 59M & 191G & 69.82\\
\hline
\end{tabular}
\end{minipage}
\subcaption{{Decoder layers $L$}.}
\label{tab:ablation-decoderlayers}
\end{minipage}\hfill
\begin{minipage}[t]{0.21\textwidth}
\vspace{0pt}
\raggedright
\begin{minipage}[t][62bp][t]{\linewidth}
\vspace{0pt}
\centering
\begin{tabular}{@{}cccc@{}}
\hline
K & FLOPs & \textbf{mAP} \\
\hline
$16\times16$   & 183G & 69.39 \\
$32\times32$   & 184G & 70.02 \\
\rowcolor{gray!15}
$64\times64$   & 187G & \textbf{70.68} \\
$128\times128$ & 200G & 70.40 \\
\hline
\end{tabular}
\end{minipage}
\subcaption{{Gaussian components $K$}.}
\label{tab:ablation-K}
\end{minipage}\hfill
\begin{minipage}[t]{0.26\textwidth}
\vspace{0pt}
\raggedright
\begin{minipage}[t][62bp][t]{\linewidth}
\vspace{0pt}
\centering
\begin{tabular}{@{}ccc|ccc@{}}
\hline
\multicolumn{3}{c|}{Varying $\beta$}
& \multicolumn{3}{c}{Varying $\tau$} \\
\cline{1-3}\cline{4-6}
$\beta$ & $\tau$ & \textbf{mAP}
& $\beta$ & $\tau$ & \textbf{mAP} \\
\hline
$0.100$ & $\ln 2$ & 69.25
& $0.050$ & $2\ln 2$ & 67.74 \\
$0.025$ & $\ln 2$ & 69.11
& $0.050$ & $\ln 2/2$ & 68.25 \\
\rowcolor{gray!15}
$0.050$ & $\ln 2$ & \textbf{70.68}
& $0.050$ & $\ln 2$ & \textbf{70.68} \\
\hline
\end{tabular}
\end{minipage}
\subcaption{{Encoding parameters $\beta$ and $\tau$}.}
\label{tab:ablation-encoding}
\end{minipage}\hfill
\begin{minipage}[t]{0.16\textwidth}
\vspace{0pt}
\raggedright
\begin{minipage}[t][62bp][t]{\linewidth}
\vspace{0pt}
\centering
\begin{tabular}{@{}cc@{}}
\hline
$\sigma$ & \textbf{mAP} \\
\hline
Random    & 69.93 \\
Hungarian & 70.59 \\
\rowcolor{gray!15}
Identity  & \textbf{70.68} \\
\hline
\end{tabular}
\end{minipage}
\subcaption{{Pairing strategy $\sigma$}.}
\label{tab:ablation-pairing}
\end{minipage}\hfill
\begin{minipage}[t]{0.18\textwidth}
\vspace{0pt}
\raggedright
\begin{minipage}[t][62bp][t]{\linewidth}
\vspace{0pt}
\centering
\begin{tabular}{@{}ccc@{}}
\hline
MaLo & GMPP & \textbf{mAP} \\
\hline
             &              & 67.22 \\
$\checkmark$ &              & 69.73 \\
\rowcolor{gray!15}
$\checkmark$ & $\checkmark$ & \textbf{70.68} \\
\hline
\end{tabular}
\end{minipage}
\subcaption{{Network components.}}
\label{tab:ablation-components}
\end{minipage}
\vspace{-1.5em}
\end{table*}

\textbf{Results on DOTA-v1.5/2.0.}
\Cref{tab:dotav2Results} presents the performance comparison on DOTA-v1.5/2.0.
All diffusion- and FM-based detectors are evaluated with 300 boxes and 1 iterative step.
MaLoFlowDet (1@300) achieves 69.43\% mAP on DOTA-v1.5 and 56.00\% mAP on DOTA-v2.0, demonstrating its competitiveness against existing detectors.

\textbf{Results on DIOR-R.}
\Cref{tab:diorResults} presents the performance comparison on DIOR-R.
Results per category are detailed in the supplementary material.
MaLoFlowDet (3@900) achieves 72.49\% in terms of mAP, surpassing all compared approaches.
With MaLo, Rotated FlowDet (3@300) achieves an improvement of 1.40 mAP points.
These results are consistent with those on DOTA-v1.0.

\subsection{Ablation Study}
We conduct ablation experiments on MaLoFlowDet with a ResNet-50~\cite{he2016deep} backbone on DIOR-R, using 300 boxes and 1 iterative step during inference by default.

\begin{figure}[!t]
  \centering
  \begin{subfigure}{1.\linewidth}
    \centering
    \includegraphics[width=\linewidth]{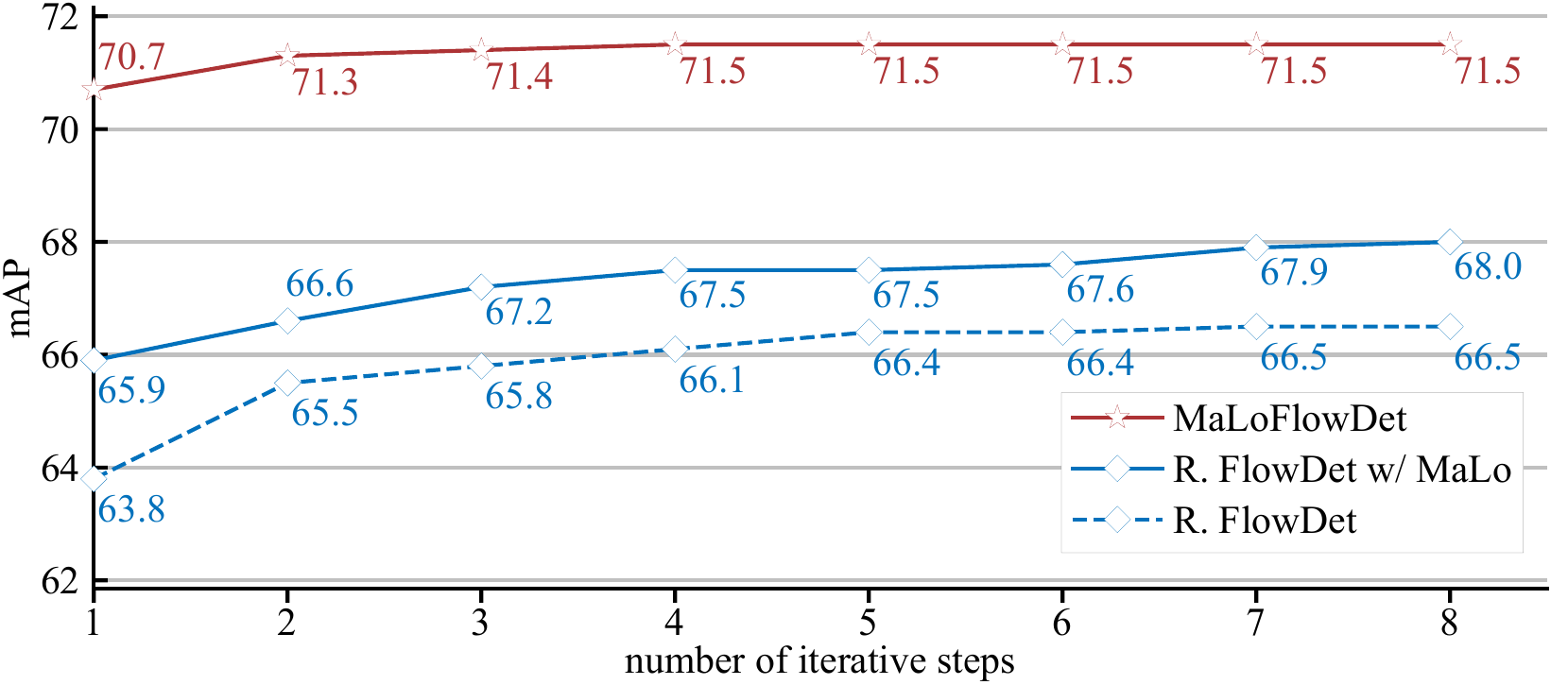}
    \caption{Varying numbers of iterative steps with 300 boxes.}
    \label{fig:IterativeStep}
  \end{subfigure}
  \\[0.5em]
  \begin{subfigure}{1.\linewidth}
    \centering
    \includegraphics[width=1.\linewidth]{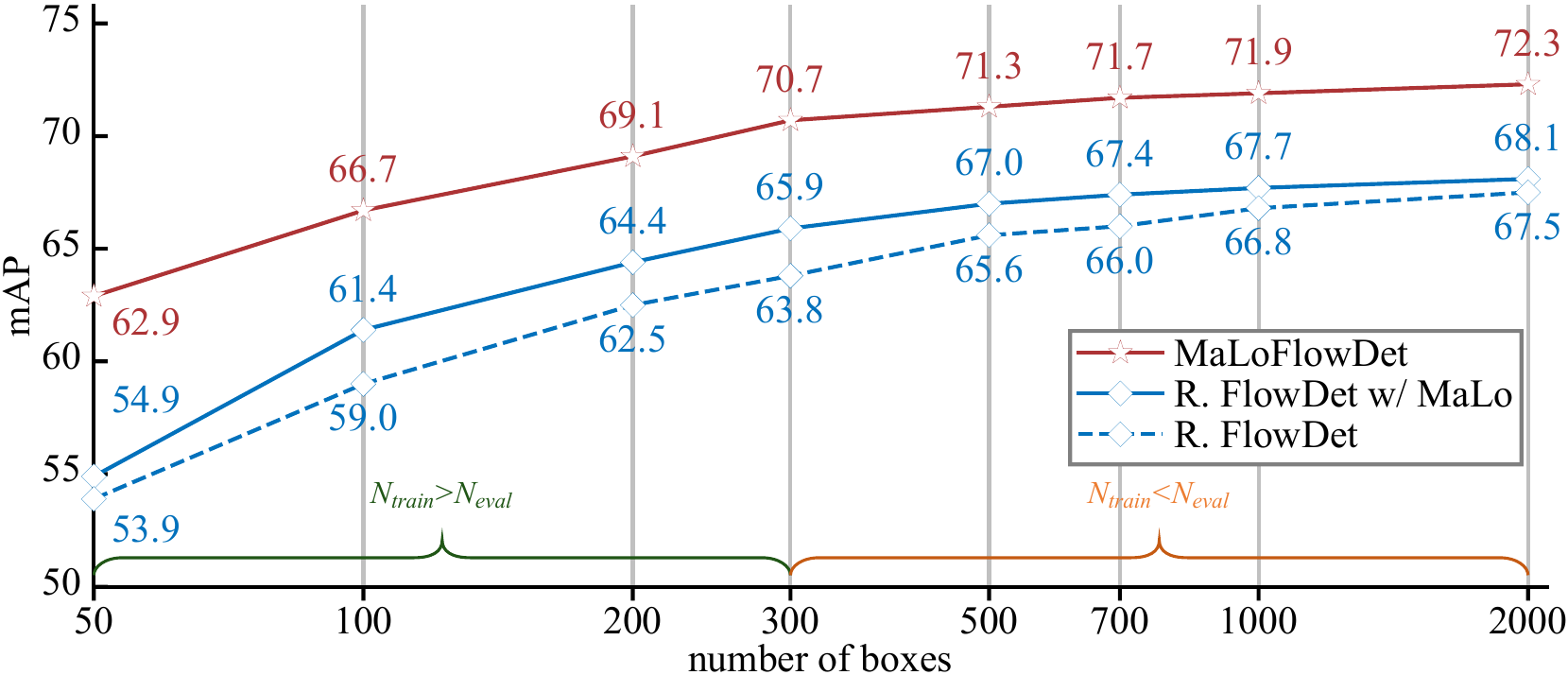}
    \caption{Varying numbers of boxes with 1 iterative step.}
    \label{fig:DynamicBox}
  \end{subfigure}
  \par\vspace{-5pt}
  \caption{Results with different numbers of iterative steps and boxes on DIOR-R.}
  \label{fig:IterativeStep&DynamicBox}
  \vspace{-1em}
\end{figure}

\textbf{Decoder layers $L$.}
We evaluate different numbers of decoder layers in \cref{tab:ablation-decoderlayers}.
As the number of decoder layers increases, the parameter count and FLOPs increase.
We adopt $L=6$ to balance accuracy and model complexity.

\textbf{Gaussian components $K$.}
\Cref{tab:ablation-K} presents the ablation results for different numbers of GMPP components.
Increasing $K$ from $16\times16$ to $64\times64$ improves mAP from 69.39\% to 70.68\%.
Increasing it further to $128\times128$ raises the computational cost without improving accuracy.
Therefore, we adopt $K=64\times64$ as the default setting.

\begin{table}[!t]
  \caption{Alignment during iterative refinement.
    Drop rate is the fraction of Euler updates that decrease IoU.
    Mean IoU drop measures the average decrease over updates that reduce IoU.}
  \label{tab:CG_consistency}
  \centering
  \renewcommand{\arraystretch}{1}
  \resizebox{\linewidth}{!}{%
    \begin{tabular}{@{}l|ccc|ccc@{}}
      \toprule[1.0pt]
      Metrics
        & \multicolumn{3}{c|}{Drop rate (\%) $\downarrow$}
        & \multicolumn{3}{c}{Mean IoU drop $\downarrow$} \\
        \midrule[0.5pt]
        Euler steps & Step 1 & Step 2 & Average & Step 1 & Step 2 & Average \\
        \midrule[0.5pt]
      Conv. OBB & 10.08\% & 9.98\% & 10.02\% & 0.16 & 0.23 & 0.19 \\
      MaLo & 0.14\% & 0.30\% & 0.22\% & 0.02 & 0.02 & 0.02 \\
      \bottomrule[1.0pt]
    \end{tabular}%
    }
  \vspace{-1em}
\end{table}

\textbf{Encoding parameters $\beta$ and $\tau$.}
These parameters control the normalization of the matrix logarithm.
As shown in \cref{tab:ablation-encoding}, increasing or decreasing either parameter from its default value degrades performance.
The combination of $\beta=0.05$ and $\tau=\ln 2$ yields the highest mAP among the evaluated settings and is therefore adopted as the default.

\textbf{Pairing strategy $\sigma$.}
The pairing strategy determines which target is associated with each initial box during interpolant construction.
\Cref{tab:ablation-pairing} compares random pairing, Hungarian matching, and identity pairing.
Identity pairing achieves the highest mAP while avoiding additional assignment optimization.

\textbf{Network components.}
We evaluate the effectiveness of MaLo and GMPP.
As shown in \cref{tab:ablation-components}, removing GMPP reduces mAP by 0.95 points, while further removing MaLo decreases mAP by another 2.51 points.
These results indicate that both components improve detection performance.

\subsection{Further Evaluation}

\textbf{Iterative evaluation.}
We evaluate the performance by increasing the number of iterative steps from 1 to 8.
As shown in \cref{fig:IterativeStep}, both Rotated FlowDet and MaLoFlowDet benefit from additional iterative steps.
Incorporating MaLo into Rotated FlowDet yields an average improvement of approximately 1.4 mAP points across the evaluated step counts.

\textbf{Dynamic number of boxes.}
We investigate how the number of proposal boxes affects Rotated FlowDet and MaLoFlowDet.
All models are trained with 300 boxes and evaluated with $N_\mathrm{eval}$ ranging from 50 to 2000.
As shown in \cref{fig:DynamicBox}, detection accuracy improves as the number of boxes increases.
Specifically, MaLoFlowDet achieves an improvement of 9.4 mAP points as $N_\mathrm{eval}$ increases from 50 to 2000.
Incorporating MaLo into Rotated FlowDet consistently improves performance across different box counts.

\begin{figure}[!t]
  \centering
  \includegraphics[width=1.\linewidth]{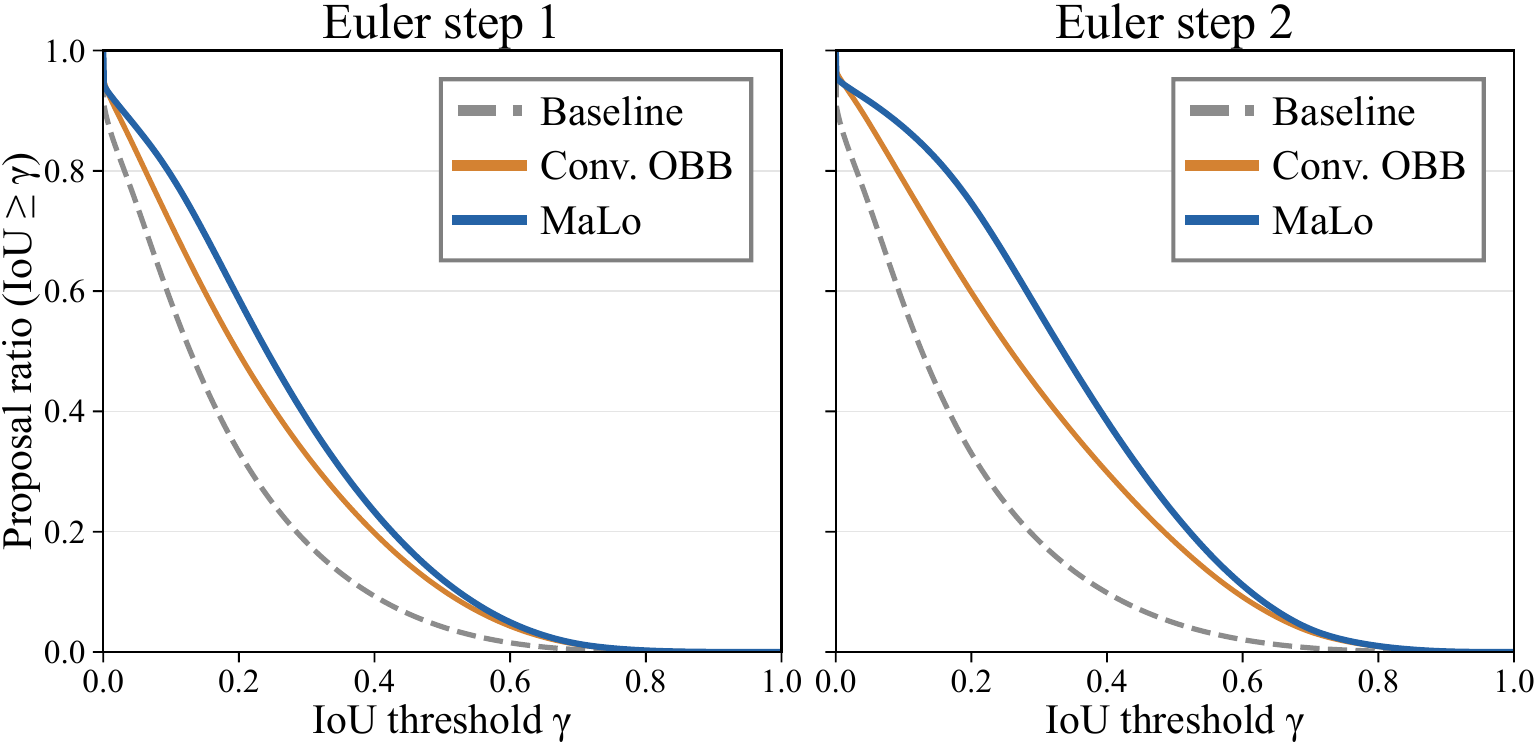}
  \caption{Alignment analysis of MaLoFlowDet on DIOR-R.}
  \label{fig:alignment}
  \vspace{-1.5em}
\end{figure}

\textbf{Alignment during inference.}
We investigate alignment during iterative refinement in MaLoFlowDet (3@300).
At each iteration, an Euler step refines proposal coordinates toward the predicted targets.
We compare Euler steps under MaLo and conventional OBB representations.
Specifically, we measure IoU changes between proposals and their predicted targets before and after each Euler step.
As shown in \cref{tab:CG_consistency}, MaLo reduces the drop rate from 10.02\% to 0.22\% and the mean IoU drop from 0.19 to 0.02 on average.
\Cref{fig:alignment} further presents the ratio of proposals with IoU $\geq\gamma$ after each step, using the corresponding ratio before the step as the baseline.
MaLo increases this ratio at both steps, particularly at low-to-moderate IoU thresholds.
These results support the effectiveness of MaLo in mitigating misalignment during inference.

\begin{table}[!t]
  \caption{Results of applying MaLo to different approaches on DIOR-R.
  Rep. stands for Representation.}
  \label{tab:transferability}
  \centering
  \renewcommand{\arraystretch}{1}
  \resizebox{\linewidth}{!}{%
    \begin{tabular}{l*{6}{c}}
        \toprule
        Approach & Back. & Rep. & APL & BR & WM & \textbf{mAP} \\
        \midrule
        \rowcolor{gray!15}
        \multicolumn{7}{l}{$\blacktriangledown$~\textit{Diffusion}} \\
        \multirow{2}{*}{R. DiffusionDet~\cite{chen2023diffusiondet} (3@300)} & \multirow{2}{*}{R50} & Conv. & 70.73 & 47.27 & 68.95 & 66.78 \\
        &  & MaLo & 76.09 & 48.77 & 68.60 & \textbf{67.81} \\
        \midrule
        \rowcolor{gray!15}
        \multicolumn{7}{l}{$\blacktriangledown$~\textit{One-stage}} \\
        \multirow{2}{*}{Rotated RetinaNet~\cite{lin2017focal}} & \multirow{2}{*}{R50} & Conv. & 61.05 & 15.53 & 58.97 & 54.13 \\
        &  & MaLo & 62.61 & 25.25 & 61.88 & \textbf{58.21} \\
        \midrule
        \rowcolor{gray!15}
        \multicolumn{7}{l}{$\blacktriangledown$~\textit{Two-stage}} \\
        \multirow{2}{*}{RoI Transformer~\cite{roitransformer}} & \multirow{2}{*}{R50} & Conv. & 62.93 & 37.78 & 65.29 & 60.11 \\
        &  & MaLo & 63.18 & 44.81 & 66.46 & \textbf{64.74} \\
        \midrule
        \rowcolor{gray!15}
        \multicolumn{7}{l}{$\blacktriangledown$~\textit{End-to-end}} \\
        \multirow{2}{*}{R. Deformable DETR~\cite{zhu2020deformable}} & \multirow{2}{*}{R50} & Conv. & 59.07 & 38.15 & 59.42 & 61.06 \\
        &  & MaLo & 68.37 & 42.12 & 67.21 & \textbf{65.12} \\
        \bottomrule
    \end{tabular}%
    }
  \vspace{-1em}
\end{table}

\textbf{Effectiveness and transferability of MaLo.}
Gradient conflicts can also occur in existing approaches.
To evaluate MaLo in these settings, we replace the conventional OBB representation in existing detectors with MaLo.
We adopt widely used $\mathcal{L}_{1}$ and KLD~\cite{yang2021learning} regression losses for all approaches.
$\mathcal{L}_{1}$ is computed in the respective coordinate space, while KLD is evaluated between Gaussian distributions corresponding to the predicted and target boxes.
For each representation, diffusion-based approaches are retrained for 72 epochs, while other approaches are retrained for 36 epochs.
As shown in \cref{tab:transferability}, MaLo improves mAP for all approaches.
These results demonstrate the effectiveness and transferability of MaLo across existing approaches.

\begin{table}[!t]
  \caption{Comparison of parameter counts and FLOPs for $1024\times1024$ pixel inputs.}
  \label{tab:efficiency}
  \centering
  \renewcommand{\arraystretch}{1}
  \setlength{\tabcolsep}{2pt}
  \resizebox{\linewidth}{!}{%
    \begin{tabular}{@{}c|ccccc@{}}
      \toprule[1.0pt]
      \textbf{Approach}
        & R. D. DETR~\cite{zhu2020deformable}
        & ARS-DETR~\cite{arsdetr}
        & O. Former~\cite{orientedformer}
        & R. FlowDet~\cite{baty2025flowdet}
        & \textbf{MaLoFlowDet} \\
        \midrule[0.5pt]
      \textbf{Params}
      & 41M & 41M & 106M & 111M & 56M \\
      \textbf{FLOPs}
      & 207G & 206G & 528G & 172G & 187G \\
      \bottomrule[1.0pt]
    \end{tabular}%
  }
  \vspace{-1em}
\end{table}

\textbf{Efficiency.}
We measure the efficiency of MaLoFlowDet (1@300) in terms of the number of parameters and FLOPs.
As shown in \cref{tab:efficiency}, MaLoFlowDet has fewer parameters than the FM-based baseline and requires fewer FLOPs than most of the compared detectors.

\begin{figure}[!t]
  \centering
  \includegraphics[width=.95\linewidth]{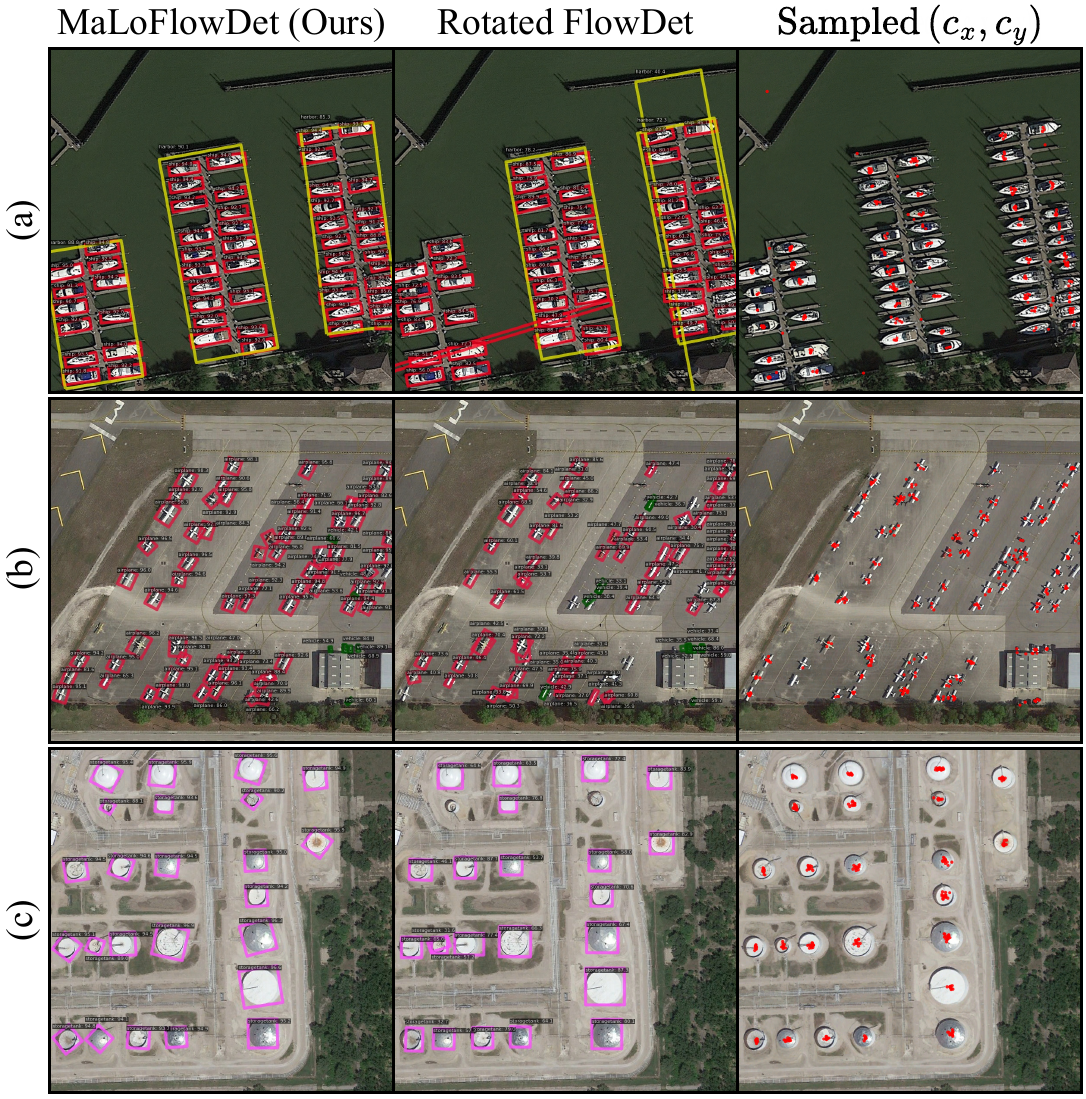}
{
  \phantomsubcaption\label{fig:visualization-a}%
  \phantomsubcaption\label{fig:visualization-b}%
  \phantomsubcaption\label{fig:visualization-c}%
  }
  \caption{Visualization of detection results and box centers sampled from GMPP.}
  \label{fig:visualization}
  \vspace{-1.5em}
\end{figure}

\textbf{Visualization.}
The two leftmost columns of \cref{fig:visualization} compare detection results.
MaLoFlowDet successfully localizes small, elongated, and densely arranged objects, while Rotated FlowDet produces several misaligned predictions.
The rightmost column shows proposal centers sampled using GMPP.
As can be seen, the sampled centers concentrate around potential foreground regions.

\subsection{Discussion}
Similar to existing approaches that leverage the Gaussian covariances of OBBs~\cite{yang2021rethinking,yang2021learning,yang2022detecting,marques2025gaucho}, MaLo also suffers from decoding ambiguity.
Specifically, squares with different orientations can correspond to the same Gaussian distribution, making their orientations ambiguous during decoding.
As shown in \cref{fig:visualization-c}, MaLoFlowDet accurately localizes the centers of square objects but struggles with their orientations.
A promising direction for future work is to address this limitation by combining MaLo with conventional OBB representations in a complementary manner.

\section{Conclusion}

In this paper, we propose MaLoFlowDet, an FM-based approach for oriented object detection.
Specifically, we first identify coordinate–geometry inconsistency in the conventional Oriented Bounding Box (OBB) representation.
This inconsistency manifests as misalignment during inference and conflicting gradients during training, both of which can adversely affect detection performance.
To mitigate this inconsistency, MaLoFlowDet incorporates Matrix-Log (MaLo), a novel OBB representation that encodes box covariance matrices using the matrix logarithm.
MaLo achieves stronger correlations between coordinate distances and geometric discrepancies, as well as better gradient alignment.
Experiments on four datasets demonstrate the competitive detection performance of MaLoFlowDet.
Further evaluations show that integrating MaLo into existing detectors improves detection accuracy, supporting the transferability of MaLo across detection approaches.

\section*{LLM Usage Statement}

Large language models (LLMs), specifically ChatGPT and DeepSeek, were used to assist with manuscript writing and language polishing.
Their use was limited to grammar correction, improvements in clarity and readability, and literature searches to identify potentially overlooked relevant studies.

It is important to note that LLMs were not involved in developing research ideas, designing methodologies or experiments, conducting data analyses, or drawing scientific conclusions.
All research concepts, experimental designs, analyses, and findings were independently produced and validated by the authors.
The contributions of LLMs were solely focused on improving the language quality of the manuscript and searching for relevant literature, with no involvement in the scientific content or data analyses.

The authors take full responsibility for the manuscript, including any AI-generated or AI-polished text.
All AI-assisted revisions and suggested references were independently reviewed and verified by the authors.
The authors also ensured that all AI-assisted content adhered to ethical guidelines and did not contribute to plagiarism or scientific misconduct.

{
    \small
    \bibliography{main}
}

\end{document}